\documentclass[9pt,conference]{IEEEtran}
\IEEEoverridecommandlockouts
\usepackage{cite}
\usepackage{amsmath,amssymb,amsfonts}
\usepackage{algorithmic}
\usepackage{graphicx}
\usepackage{textcomp}
\usepackage{xcolor}
\usepackage{bm}
\usepackage{multirow}
\usepackage{subcaption}
\def\BibTeX{{\rm B\kern-.05em{\sc i\kern-.025em b}\kern-.08em
    T\kern-.1667em\lower.7ex\hbox{E}\kern-.125emX}}

\DeclareMathOperator*{\argmax}{arg\,max}
    
\begin{document}

\title{Obtaining objective labels and analysing annotator subjectivity by using a Rasch model for ordinal speech processing}

\author{\IEEEauthorblockN{Jeremy H. M. Wong and Nancy F. Chen}
\IEEEauthorblockA{\textit{Institute for Infocomm Research (I\textsuperscript{2}R), A\textsuperscript{$\star$}STAR, Singapore}\\
jeremy\textunderscore wong@i2r.a-star.edu.sg}
}

\maketitle

\begin{abstract}
In datasets for subjective tasks, disagreement between annotators is often accommodated by recording annotations from multiple annotators for each datapoint. However, it is more convenient to train and evaluate models against a scalar reference. In ordinal tasks, where outputs follow a monotonic order, the standard approach of computing the scalar reference as either the mean, median, or majority vote of the multiple annotations does not consider the differing bias between groups of annotators and assumes linearity of the output. This paper proposes to compute the scalar reference using a Rasch model. This expresses differing annotator bias, avoids linear assumptions, and allows control of the set of confounding variables that should influence the reference. Demonstrations on MSP-Podcast emotion recognition and speechocean762 spoken language assessment show how to use the Rasch model to compute a scalar reference, analyse confounders in the dataset, and compare multiple trained models.
\end{abstract}


\section{Introduction}

In tasks such as Emotion Recognition (ER), Spoken Language Assessment (SLA), and medical diagnostics, subjective interpretation of the range of output values may yield variability between annotations from different annotators. In \cite{mower2009}, the significance of such subjectivity is sufficient to justify naming emotions that annotators disagree upon as non-prototypical. This paper considers subjective tasks that are also ordinal in nature, where output values are monotonically ordered. Examples of aspects that are subjective and can be treated as ordinal in ER include valence, arousal, and dominance, while in SLA these include pronunciation accuracy, fluency, and prosody. Examples in medical diagnostics include ratings from patients relating to the degree of experienced happiness or pain, and ratings from clinicians about observations of a patient's abilities.

Datasets can express subjectivity by recording annotations from multiple annotators for each datapoint \cite{lotfian2019,junbozhang2021,busso2008,lea2021}. However, it is simpler to train and evaluate with a scalar reference than multiple annotations. This requires a scalar reference to be computed, which approximates the objective ground truth. A standard approach is to compute this as the mean, median, or majority vote of the annotations from the multiple annotators \cite{lotfian2019,junbozhang2021,busso2008}. However, these have a strong assumption that each datapoint is annotated independently of other datapoints. This ignores confounding variables that influence the observed annotations. For example, this does not adequately represent the situation when the set of annotators is not consistent across all datapoints. Here, a differing bias of the annotators between datapoints may penalise or boost the annotations. Furthermore, a mean assumes a linear interpretation between the possible annotation values. A scalar reference can also be estimated using proportional reduction mean squared error \cite{loukina2020}, which computes the mean between annotators, but assumes linearity of the output values and that all annotators abide by the same labelling variance. The approach in \cite{dawid1979} uses a model that expresses the categorical nature of the subjective task, but not the ordinality, to compute the reference. These approaches each make assumptions that may be mismatched with the reality of the data. Using a reference computed from these methods raises questions about the reliability of the trained model and performance measurements.

It is also useful to analyse the dataset, to gain insights into the subjective characteristics. Subjective data can be analysed by computing the inter-annotator agreement as a correlation between the annotations from different annotators for the same input datapoints \cite{huayunzhang2021}. This provides an indication of an upper bound of how well a model trained on this data can be expected to compute outputs that agree with the reference annotations. Comparing inter-annotator correlations may also identify outlier annotators, whose labels deviate significantly from those of the other annotators. These inter-annotator correlations are often used to assess the quality of the labels, under the assumption that if there is insufficient agreement between the annotators, then any consensus reference obtained from the data may not be reliable.

A Rasch model \cite{rasch1960} is a probabilistic model that is explicitly formulated to express subjective and ordinal data. This paper proposes to improve the estimation of an objective scalar reference and the analysis of subjective datasets, by using a Rasch model in three ways. First, the Rasch model is used to compute a scalar reference that is a closer approximation of the objective ground truth, as a Rasch model considers differing annotator bias, does not assume linearity, and expresses confounders. An additional advantage is that the latter allows the control of which confounding variables, referred to as facets, should affect the computed scalar reference. Through this, the reference can be tailored toward the intended interpretation for each application. A task model can then be trained and evaluated with this reference. Second, the Rasch model is applied to analyse the bias of each facet and provide additional insights into the dataset. Examples of such analyses are to rank the annotators in order of severity, to rank emotions in order of resistance to being expressed, and to rank items in order of difficulty. Third, when given one or more task models, these task models can themselves be treated as annotators. The Rasch model can be used to rank the bias of the task models against each other and the human annotators. This provides information to the system designer about the relative biases of the task models, which is complementary to performance accuracy, to aid in the decision of which task model to use and to guide further improvements to the task model.

In summary, this paper proposes to apply the Rasch model for subjective and ordinal speech processing tasks in three ways:
\begin{itemize}
\item To compute an approximation to the objective ground truth reference in a way that expresses confounding variables in a principled framework. This is novel in its application to speech processing tasks.
\item To analyse the characteristics of a subjective dataset, while considering confounders in a principled way. This is novel in its application to speech processing tasks.
\item To compare between multiple task models and reveal their relative biases compared with human annotators, again while considering confounders in a principled way. This is a novel application of the Rasch model.
\end{itemize}

\section{Related work}

This paper considers annotations that can be interpreted in their absolute values. For example, an emotion arousal at the high end of the scale indicates a strong degree of emotional expression, while one at the low end of the scale indicates a minimal expression. Work in \cite{parthasarathy2018} instead argues that annotators may exhibit improved agreement when ranking between pairs of datapoints, compared to when assigning an absolute value as the annotation. From this motivation, \cite{parthasarathy2018} designs a task model architecture, and approaches for training and evaluation, when the annotation is expressed as pair-wise ranked preferences. Work in \cite{jingyaowu2023} builds upon this by combining both absolute annotations and pair-wise ranking annotations into a single framework.

This paper considers tasks with one output per datapoint, segment, or sentence. The dynamics of how subjective annotations change over the duration of a speech segment can also be studied across the speech segment duration \cite{dang2017,dang2018}.

Going beyond the simplicity of a scalar reference, a model can instead be trained toward each of the multiple annotations \cite{wong2023r,wong2023gpdatauncertainty,wong2024betagp}, or toward both the mean and standard deviation of the annotations with multi-task learning \cite{eyben2012,han2017,wu2023}. This improves uncertainty expression \cite{wong2023r}, but some may consider this as a more complex design. 

This paper assumes that inter-annotator disagreement arises primarily from differing subjective biases between the annotators. Work in \cite{fleisig2024} provides a thorough discussion about other sources of disagreement, focusing on natural language processing tasks. Another possible source of disagreement is from accidental labelling errors or misinterpretations of the rubric. The approach in this paper implicitly accommodates this to some degree, in the sense that any probabilistic model can accommodate some labelling error by allowing assignment of non-zero probability to multiple annotation values. Work in \cite{cook2025} instead formulates an approach for a subjective non-ordinal classification task that explicitly considers labelling errors.

\section{Subjectivity and ordinality}

A rubric is often used to unify the interpretation of the output labels among annotators, based on properties of the input data. However, it is often infeasible for the rubric to cover every situation where annotators may disagree. In these, the annotators' subjective interpretations of the rubric yield differing annotations. Furthermore, in tasks like ER, multiple emotions may simultaneously be expressed \cite{devillers2005}. Inter-annotator agreement can be improved by standardising the cases of disagreements, which increases the coverage and detail of the rubric \cite{bannister1987}. This may take the form of a committee of teachers coming to consensus about a student's grade, or a team of doctors reaching an agreement on a diagnosis. However, \cite{kelly1914} suggests that it is difficult to completely remove inter-annotator disagreement by expanding the rubric. Furthermore, adding more rules into the rubric increases its specificity toward the choices made by the rubric designers, which may then increase the potential that these rubric choices may not match a user's requirements. Also, the iterative process of testing for annotator agreement, expanding the rubric, and then collecting more annotations with the expanded rubric is labour intensive for the annotators. The Rasch model provides a framework that accommodates differing subjective interpretations from the annotators, and is thus more tolerant to inter-annotator disagreement. This reduces the need to force inter-annotator agreement by expanding the rubric coverage. Without the need to expand the rules in the rubric, there is less potential for mismatch between the rule choices made by the designers and the needs of the users.

Although subjectivity may manifest for both categorical and ordinal aspects, this paper focuses only on ordinals. These are variables whose values follow a monotonic order. A Likert scale \cite{likert1932} is often used to express such variables. In this, the variables can take possible integer values between a set minimum and maximum. For subjective and ordinal tasks, the input characteristics that define each output ordinal value may not vary linearly. It is also often difficult to precisely define what characteristics should justify transitions between consecutive annotation values, let alone enforcing the characteristic changes to be linear. For ordinal aspects, subjectivity may manifest as different interpretations between annotators about translational offsets to the annotation values and the input characteristics that justify thresholds between consecutive values.

\section{Many-facet Rasch model}
\label{sec:rasch}

This paper proposes to apply a Rasch model to speech processing tasks that are both subjective and ordinal, for the purposes of approximating an objective ground truth reference discussed in section \ref{sec:nonsubjective_reference},  analysing the data discussed in section \ref{sec:analysis}, and comparing multiple task models discussed in section \ref{sec:model_selection}. This section discusses the framework underlying the Rasch model.

A Rasch model is commonly used to inspect examination markings \cite{rasch1960} and survey ratings \cite{andrich1978}. In the many-facet Rasch model \cite{linacre1989}, the observed multiple annotations are assumed to be influenced by several confounding variables, called facets. Domain expertise is required to choose the confounders, and the choice is restricted to the meta-information recorded in the dataset. Take, for example, a dataset that records meta-information of speaker identity, $n_i$, and annotator identity, $j$, for each speech segment, $i$. Then, it is possible to choose the speaker and annotator as potential confounders that may influence the annotation. Note that this choice of facets is simply for the purpose of demonstration. For each specific deployment scenario, domain expertise can guide a more appropriate choice of facets. With this facet choice, the Rasch model computes the ratio between the probabilities that annotator $j$ would label segment $i$ with either of the consecutive integer values of $k-1$ or $k$, as a linear combination of the facets,
\begin{equation}
\log P\left(k\middle|i,j\right)-\log P\left(k-1\middle|i,j\right)=d_i-c_j-b_{n_i}-s_k.
\label{eq:ratio}
\end{equation}
The Rasch model accommodates for annotator subjectivity, by conditioning on the annotator identity and choosing the annotator identity as a facet. It also uses two mechanisms to facilitate ordinality and avoid linear assumptions about the spacing between consecutive annotation values. First, it explicitly expresses a distance between how annotations of $k-1$ and $k$ should be interpreted, in $s_k$. Second, it directly computes the probability ratio between consecutive annotation values in \eqref{eq:ratio}. The contribution $c_j+b_{n_i}$ is from the confounders, $c_j$ of the bias of annotator $j$ and $b_{n_i}$ of the ability of speaker $n_i$. The remaining contribution $d_i$ is that from segment $i$, not accounted for by other facets. The linearity of \eqref{eq:ratio} allows each facet to be interpreted as the change in relative probability between consecutive annotation values, due to that facet. Intuitively, this means that the relative increase in probability when going from $k-1$ to $k$ is dependent on the characteristics of the specific speech segment, $d_i$, and the influences from the confounders $c_j$ and $b_{n_i}$. These are compared against the interpretive gap, $s_k$, between what is considered as annotation values of $k-1$ and $k$.

The absolute probability is computed by normalising \eqref{eq:ratio},
\begin{equation}
P\left(k\middle|i,j\right)=\frac{\exp\left[k\left(d_i-c_j-b_{n_i}\right)-\sum\limits_{l=0}^ks_l\right]}{\sum\limits_{k^\prime=0}^K\exp\left[k^\prime\left(d_i-c_j-b_{n_i}\right)-\sum\limits_{l^\prime=0}^{k^\prime}s_{l^\prime}\right]},
\label{eq:rasch}
\end{equation}
where $K$ is the maximum possible annotation value. This is not a discriminative mapping from input $i$ to output $k$, but is instead a generative model that expresses the probability over annotation values that the annotators might assign to each segment.

The facets first need to be estimated on the dataset, before the Rasch model can be used to infer a scalar reference in section \ref{sec:nonsubjective_reference}, or perform analyses in sections \ref{sec:analysis} and \ref{sec:model_selection}. This is done by maximising the Rasch model's probability over the dataset,
\begin{equation}
\bm{b}^\star,\bm{c}^\star,\bm{d}^\star,\bm{s}^\star=\argmax_{\bm{b},\bm{c},\bm{d},\bm{s}}\sum_i\sum_{j\in\mathcal{J}_i}\log P\left(k_{ij}^\text{ref}\middle|i,j\right),
\end{equation}
where $k_{ij}^\text{ref}$ is the recorded annotation from annotator $j$ of segment $i$, $\mathcal{J}_i$ is the set of annotators who labelled segment $i$, and $\bm{b}^\star$, $\bm{c}^\star$, $\bm{d}^\star$, and $\bm{s}^\star$ are the optimised facets. In this paper, this optimisation uses gradient descent, where the gradient is computed through the differentiation of the logarithm of \eqref{eq:rasch} with respect to the facets, $\bm{b}$, $\bm{c}$, $\bm{d}$, $\bm{s}$. Other possible optimisation approaches include Bayesian maximum marginal likelihood \cite{linacre1989} and expectation maximisation, such as used for a similar model in \cite{dawid1979}. The optima are not unique, since adding a constant to $\bm{d}$ can be offset by adding the same constant to $\bm{c}$ or $\bm{b}$. Therefore, to avoid ambiguity, it is often enforced that $s_0=0$, and that the facets other than $\bm{d}$ sum to one, $\sum_jc_j=1$, $\sum_nb_n=1$, and $\sum_ks_k=1$. The plurality of optima and the arbitrary choice of the optimisation constraints make it difficult to interpret the absolute values of the facets. Instead, the facets can be interpreted in their rank order, and possibly in their values relative to each other.

The dataset needs to be structured with full connectivity between all segments, speakers, annotators, annotation values, and other facets. If disconnected, then optimisation will yield independently estimated facet parameters for each of the connectivity sets, without meaning behind the relative differences in the values of the estimated parameters from the separate connectivity sets. Better connectivity can be encouraged while annotating the data, by increasing the overlap between the segments that are labelled by the different annotators. There is no need for every annotator to annotate every datapoint. All dataset setups used in the experiments were verified to be fully connected.

\section{Data setup}

Two speech datasets with subjective and ordinal tasks were used to demonstrate the proposed applications of the Rasch model. MSP-Podcast \cite{lotfian2019} version 1.11 for ER crawls spontaneous emotional speech from podcasts. These are annotated with categorical emotion classes, as well as ordinal aspects of valence, arousal, and dominance. Each segment is labelled by at least 5 crowd-sourced annotators, with integers between 1 and 7, representing the degree of expression. The set of annotators is not consistent for all segments. Only segments with consensus emotion classes of \emph{angry}, \emph{contempt}, \emph{disgust}, \emph{fear}, \emph{happy}, \emph{neutral}, \emph{sad}, and \emph{surprise} were used. Segments without speaker identity meta-information were excluded. The standard pre-processing in \cite{lotfian2019} further removes segments that are too short or lack meaningful content. The filtered data comprised 104012 segments with 2122 speakers and 13416 annotators, across all partitions. Speechocean762 \cite{junbozhang2021} for SLA comprises 5000 segments of read English speech from 250 native Mandarin speakers. A private communication with the dataset creators confirmed that the same 5 annotators annotated all segments. The ordinal aspects at the sentence level are pronunciation accuracy, fluency, and prosody, annotated between 0 and 10. A higher score indicates a better proficiency.

The Rasch facets need to be chosen for each task. For MSP-Podcast, $k$ may represent one of the ordinal aspects of valence, dominance, or arousal. This dataset records meta-information of speaker identity, annotator identity, and emotion class for each segment. As such, it is possible to choose a facet to represent each of these, with the Rasch model computing
\begin{equation}
P\left(k\middle|i,j\right)\propto\exp\left[k\left(d_i-c_j-b_{n_i}-e_{m_i}\right)-\sum\limits_{l=0}^ks_l\right].
\label{eq:rasch_emotion}
\end{equation}
Here, $m_i$ is the consensus emotion class for the $i$th segment and $e_{m_i}$ is its facet. A possible interpretation of this choice of facets is that $\bm{c}$ represents the bias that an annotator may have toward a lower aspect value. The facet $\bm{b}$ may represent the reluctance that the speaker experiences when aiming to express a higher aspect value. The facet $\bm{e}$ is the component that is common across all samples from the same consensus emotion class, which may be interpreted as the emotion's resistance against a high aspect value being expressed. Finally, $\bm{d}$ represents the remaining contribution, specific to each segment, which is not accounted for by the annotator, speaker, and emotion. In this example demonstration, the use of the consensus emotion class as a facet ignores the possibility of disagreement between the annotators about the labelling of the categorical emotion class. Future work may consider also incorporating such categorical non-ordinal subjectivity into the framework. The speechocean762 dataset comprises meta-information of speaker identity, gender, age, and annotator identity. In this demonstration, the speaker and annotator identities were chosen as the facets, yielding the Rasch model expressed in \eqref{eq:rasch}. Here, the facets may be interpreted similarly to when a Rasch model is applied to inspect examination markings in \cite{rasch1960}, where $\bm{b}$ represents the negative of the ability of the student and $\bm{c}$ is the severity of the annotator.

The Rasch parameters were optimised using Adam \cite{kingma2015}, with a learning rate of 0.2 for 400 iterations. The optimisation constraints were enforced through a re-parameterisation of subtracting each facet's mean from the parameters.

Future work may consider other potential facet choices, such as speaker gender, age, assessment question, topic, and domain. These can be used if the dataset meta-information records them per segment. The expressiveness of the Rasch model may be improved by considering the emotion class or the distance between annotation values, $\bm{s}$, separately for each annotator.

The experiments are not meant to demonstrate superior performance, as it may not be straightforward to compare whether one reference is better than another without a ground truth. Instead, they are examples to demonstrate the proposed applications of the Rasch model to these subjective and ordinal tasks.

\section{Non-subjective reference}
\label{sec:nonsubjective_reference}

\begin{figure*}[t]
\centering
\begin{subfigure}[t]{0.245\textwidth}
\centering
\includegraphics[width=\textwidth]{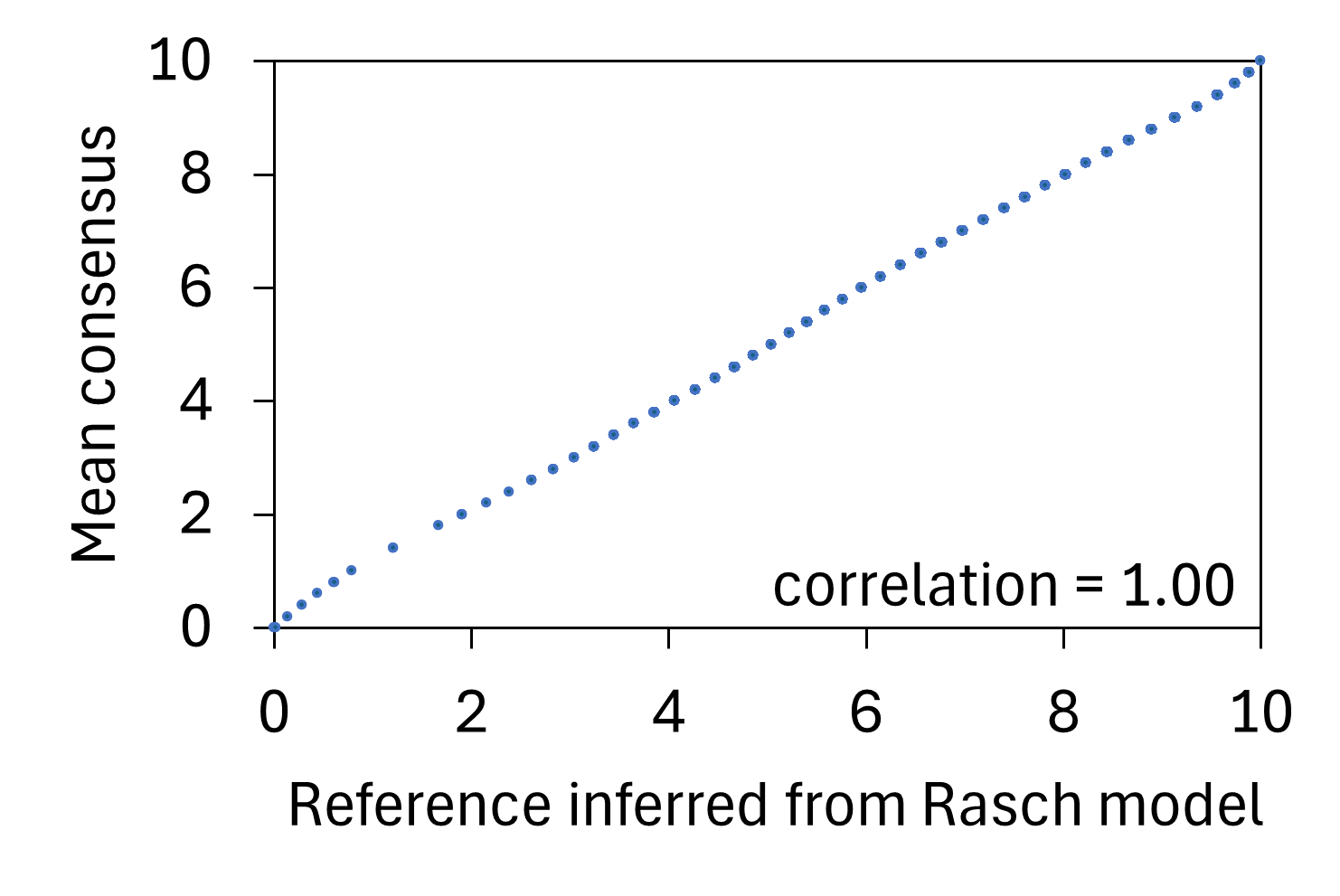}
\caption{Depend on segment and speaker, for SLA fluency}
\label{fig:correlation_speechocean762_segment_speaker}
\end{subfigure}
\begin{subfigure}[t]{0.245\textwidth}
\centering
\includegraphics[width=\textwidth]{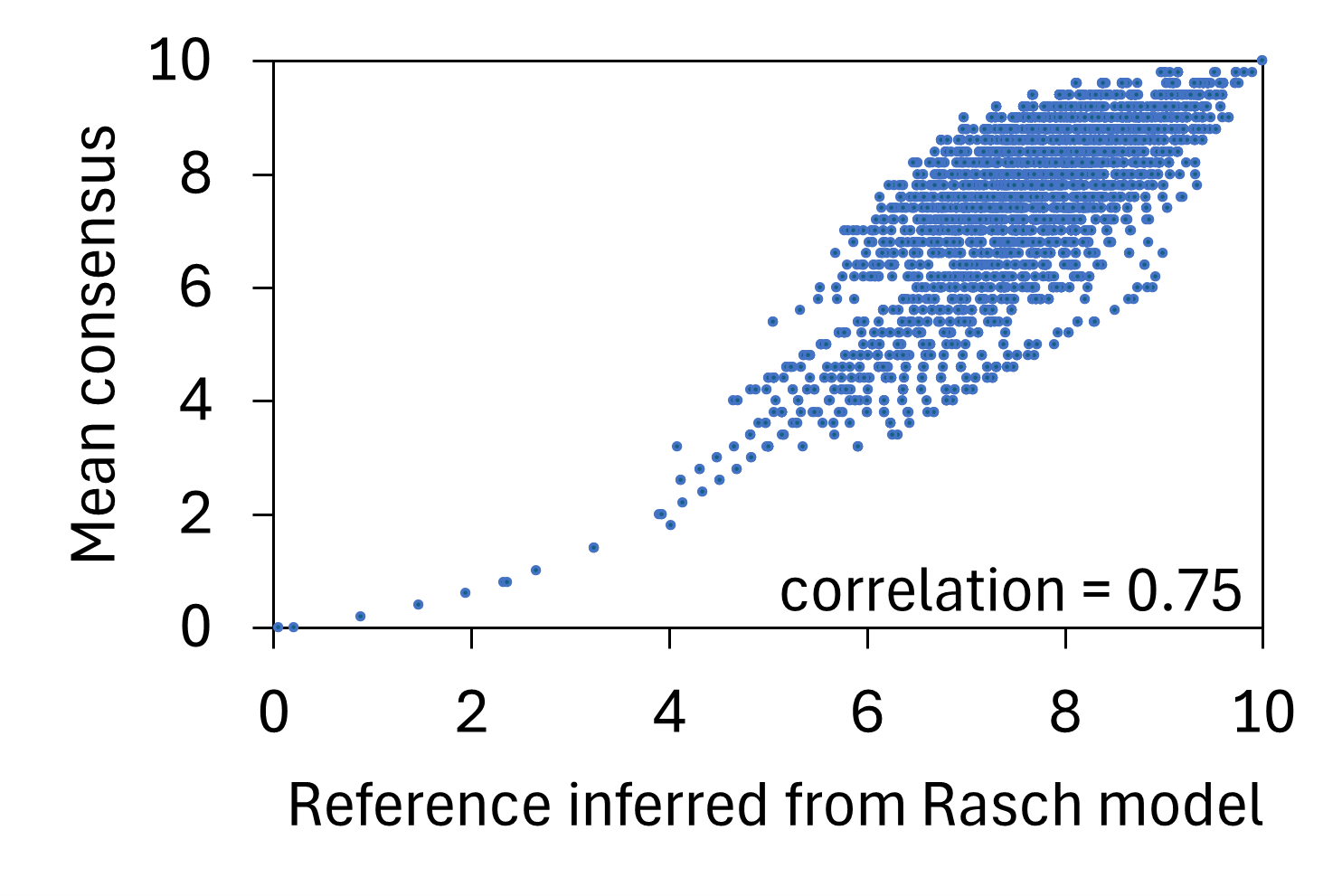}
\caption{Depend on segment only, for SLA fluency}
\label{fig:correlation_speechocean762_segment}
\end{subfigure}
\begin{subfigure}[t]{0.245\textwidth}
\centering
\includegraphics[width=\textwidth]{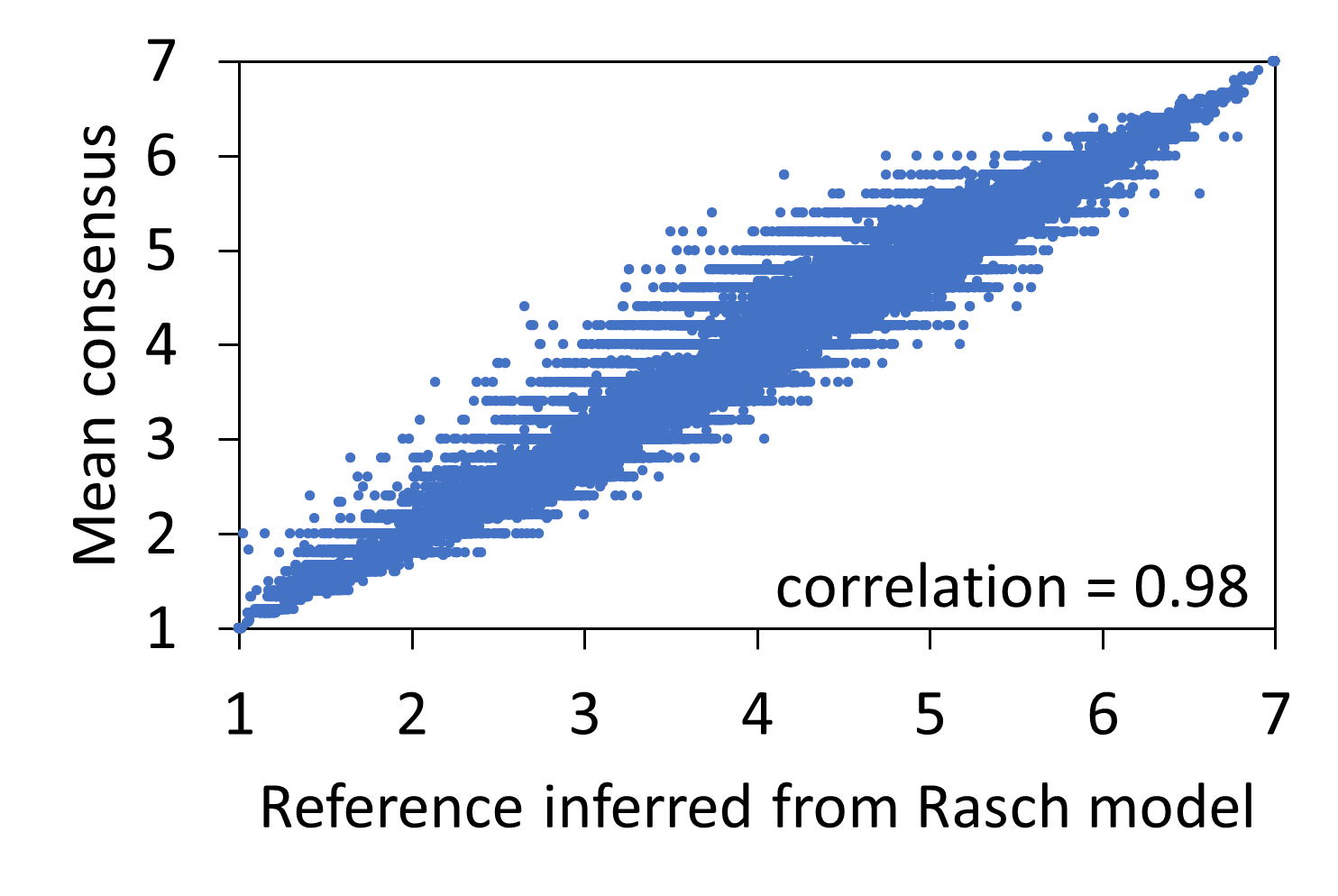}
\caption{Depend on segment, speaker, and emotion class, for emotion valence}
\label{fig:correlation_msppodcast_segment_speaker_emotion}
\end{subfigure}
\begin{subfigure}[t]{0.245\textwidth}
\centering
\includegraphics[width=\textwidth]{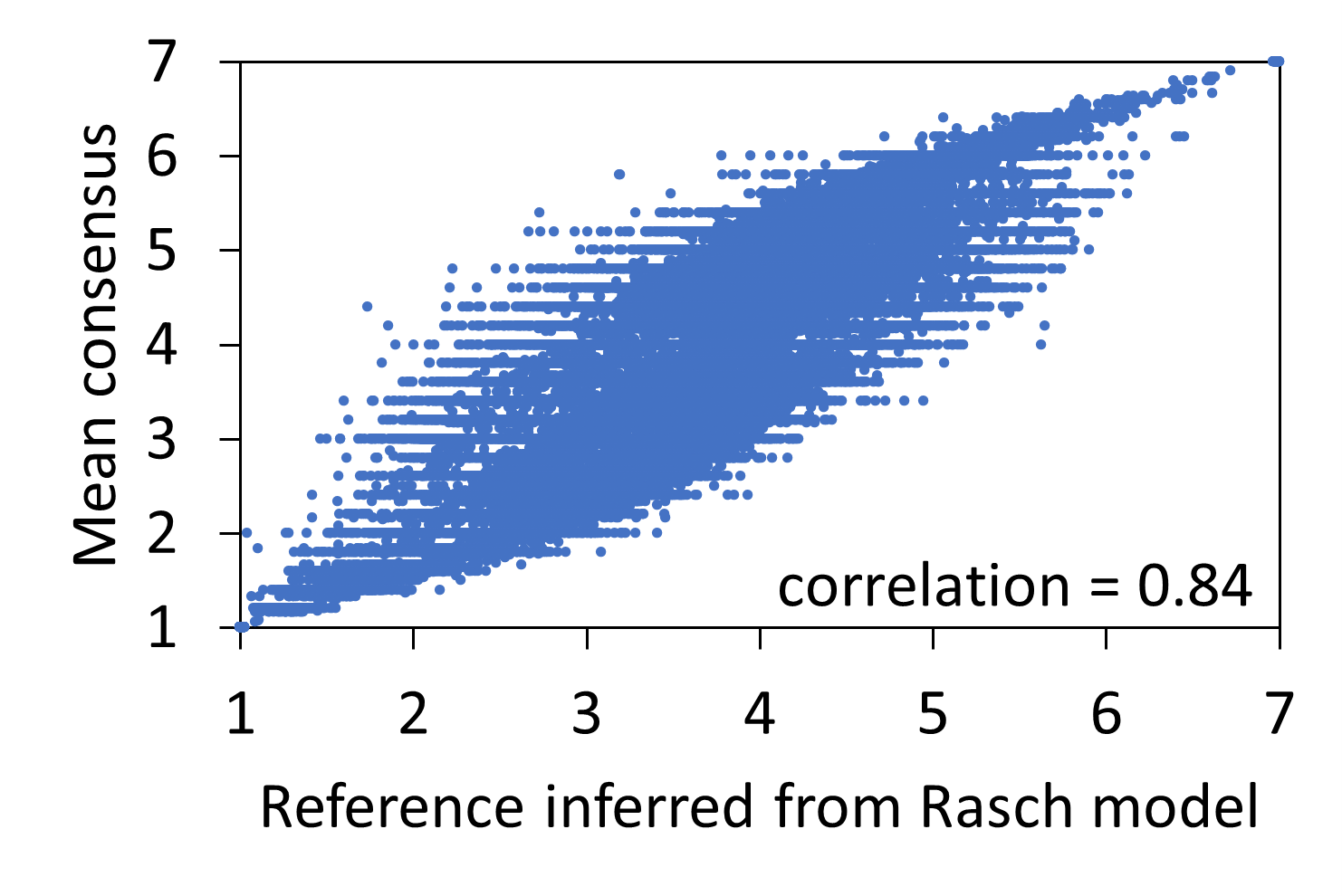}
\caption{Depend on segment and speaker only, for emotion valence}
\label{fig:correlation_msppodcast_segment_speaker}
\end{subfigure}
\caption{Reference inferred from Rasch model dependent on various facets, compared against multi-annotator mean}
\label{fig:reference}
\end{figure*}

\begin{figure}[t]
\centering
\begin{subfigure}[t]{0.49\textwidth}
\centering
\includegraphics[width=\textwidth]{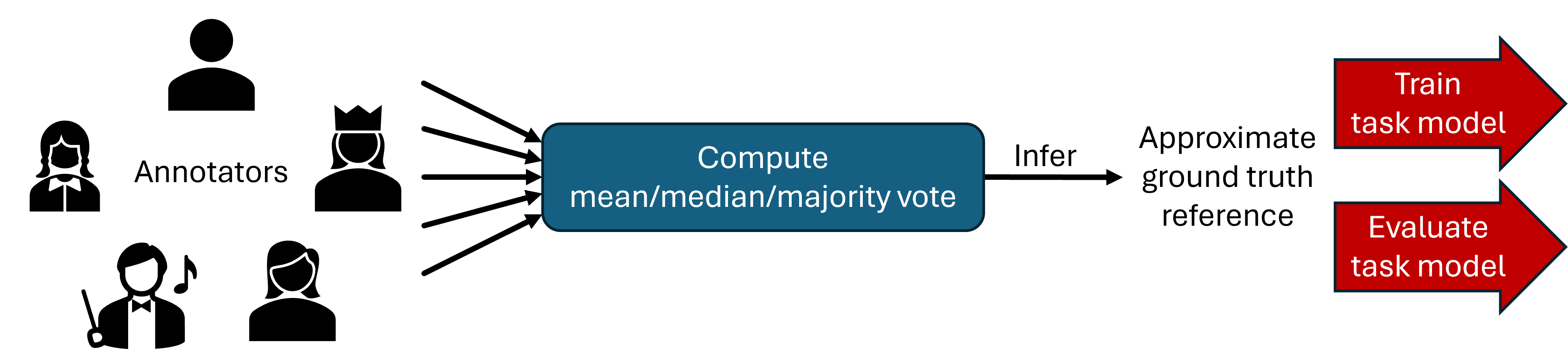}
\caption{Standard approach to approximate reference as mean, median, or majority vote of multiple annotator scores}
\label{fig:baseline}
\end{subfigure}
\begin{subfigure}[t]{0.49\textwidth}
\centering
\includegraphics[width=\textwidth]{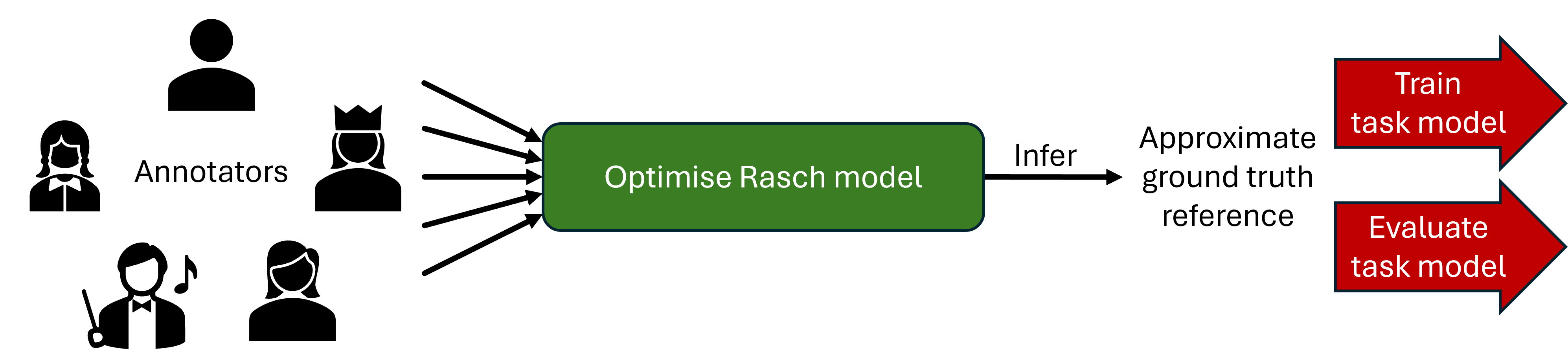}
\caption{Proposed approach of first optimising Rasch model on multiple annotator scores, then inferring approximate reference from Rasch model}
\label{fig:rasch}
\end{subfigure}
\caption{Approximate a scalar reference from multiple annotator scores, which can then be used to train and evaluate task models}
\end{figure}

This paper proposes to use a Rasch model to compute a scalar reference from multiple annotators, as illustrated in \mbox{Fig.} \ref{fig:rasch}. This improves upon the standard approach, shown in \mbox{Fig.} \ref{fig:baseline}, of the multi-annotator mean, median, or majority vote, as a Rasch model expresses differing annotator bias, does not assume linearity, and allows control of the scalar reference interpretation. Using a more appropriate reference to train and evaluate with provides better justification that the measured performance is reflective of actual user experience. Furthermore, by appropriately considering annotator bias as a confounding variable in its formulation, the Rasch model is more tolerant toward annotators with outlier behaviours, thereby reducing the need to force annotators to agree with an expanded rubric, and thus reducing the potential that the choices made in the rubric design may not suit a user's needs and easing the annotation process.

The scalar reference is computed by first choosing confounders to use as facets. A Rasch model with these facets is then optimised on the data. The scalar reference is finally inferred from the optimised Rasch model. At inference, the Rasch model has the flexibility to control which confounders influence the reference. For example, if it is intended that the reference should depend only on characteristics of the specific speech segment, but not on the speaker or annotator subjectivity, then the reference may be inferred from $P\left(k\middle|i,c=0,b=0\right)\propto\exp[kd_i-\sum_{l=0}^ks_l]$. On the other hand, if influence of the speaker is intended, then $P\left(k\middle|i,c=0\right)\propto\exp[k(d_i-b_{n_i})-\sum_{l=0}^ks_l]$ can be used. Because of the sum-to-one constraints, setting a facet to zero can be interpreted as using a mid-range value for that confounder. Setting $c=0$ allows a non-subjective reference to be inferred, corresponding to that from an annotator whose bias is in the middle of the range.

It would be ideal to compare the proposal against an objective ground truth reference. However, as is discussed in \cite{dawid1979}, the situations in which such an approach is applied are often those where it is not possible to record an objective ground truth. It is this lack of a recordable ground truth that necessitates the application of the approach to compute an approximate scalar reference in the first place. Instead, the only available reference to be compared against is that computed using the standard approach of mean, median, or majority vote of the multiple annotations. It is thus difficult to empirically prove that the proposed reference is closer to an objective ground truth than the standard reference. In \cite{dawid1979}, the lack of a ground truth reference also prevents that paper's proposed model from being evaluated against it, and the approach in that paper is also presented without evaluating against a non-existent ground truth. One may suggest to evaluate by training one task model toward the standard reference and another task model toward the proposed reference, and then to compare the task models. However, such a suggestion does not validate the benefit of the proposal, because there is no objective ground truth to evaluate each of the task models against. For now, one is left to rely on the mathematical formulation of the Rasch model in section \ref{sec:rasch}, with its improved expression of subjectivity, confounders, and non-linearity over the standard approach, to justify why it should be preferred. Two necessary conditions that the Rasch model is behaving as expected can be empirically evaluated. First, the proposed reference should exhibit a correlation against the standard reference, if it is believed that both are approximations of the ground truth. Second, since the standard approach does not separate out contributions from confounders, therefore exercising the flexibility of the proposal to exclude confounders should reduce the correlation against the standard reference.

These are demonstrated on the valence aspect for MSP-Podcast using \eqref{eq:rasch_emotion}, and sentence-level fluency for speechocean762 using \eqref{eq:rasch}. \mbox{Fig.} \ref{fig:reference} compares the scalar reference inferred from the Rasch model against the standard approach of computing the multi-annotator mean. High correlation suggests similar behaviours, while lower correlation indicates independent information. Inference was performed by choosing the mean of the Rasch probability,
\begin{equation}
k_i^\text{scalar}=\sum_kkP(k|i,c=0,\cdots),
\end{equation}
where $k_i^\text{scalar}$ is the computed scalar reference. This is analogous to the standard multi-annotator mean reference, $\sum_kkP(k|i)$, with $\|\mathcal{J}_i\|$ annotators forming the Kronecker delta mixture $P\left(k\middle|i\right)=\frac{1}{\|\mathcal{J}_i\|}\sum_{j\in\mathcal{J}_i}\delta(k,k_{ij}^\text{ref})$. The median and mode were not used to avoid discretisation artefacts.

\begin{figure*}[t]
\centering
\begin{subfigure}[b]{0.329\textwidth}
\centering
\includegraphics[width=\textwidth]{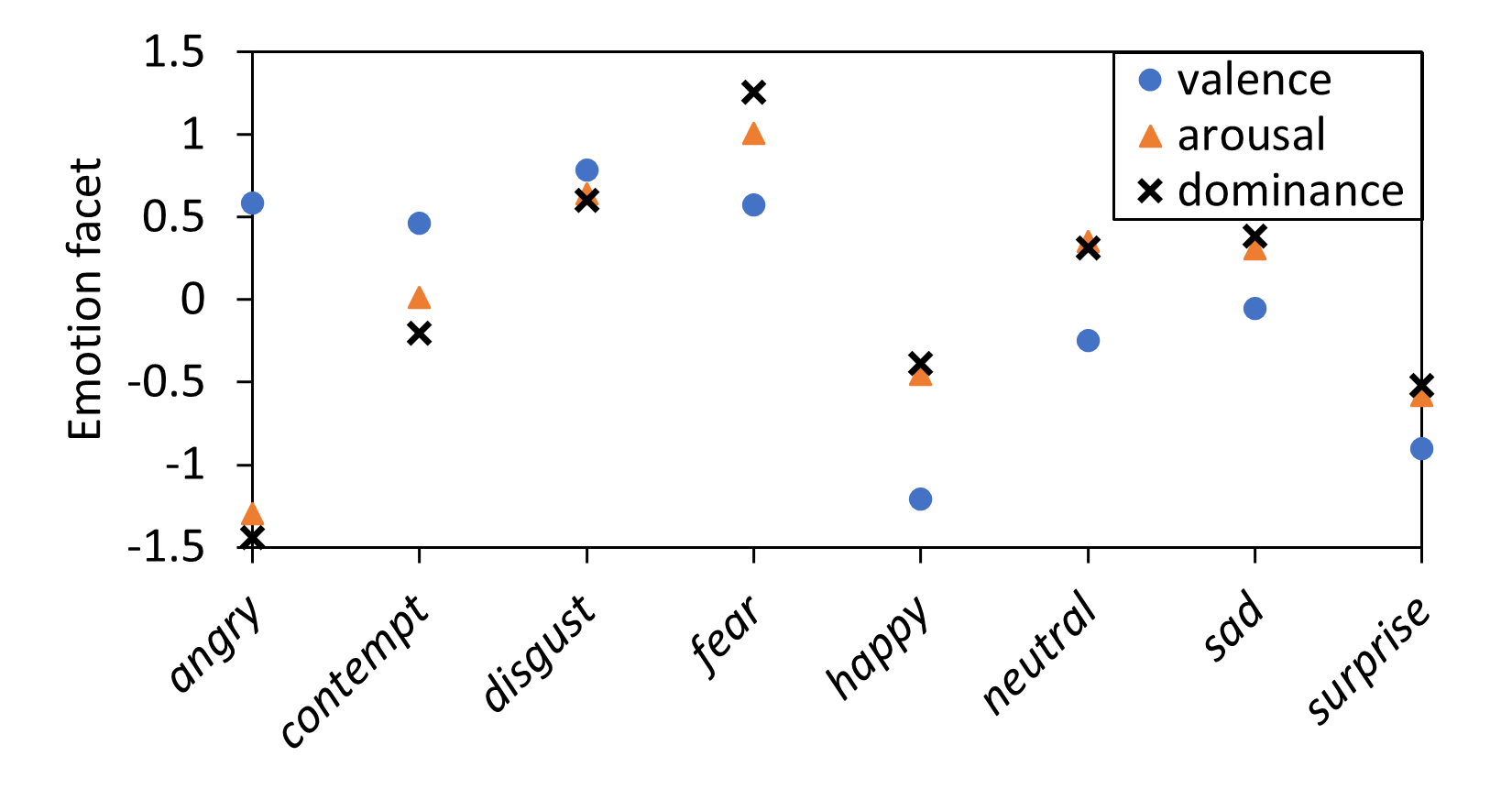}
\caption{Emotion facet in MSP-Podcast ER}
\label{fig:emotion_param_msppodcast}
\end{subfigure}
\begin{subfigure}[b]{0.329\textwidth}
\centering
\includegraphics[width=\textwidth]{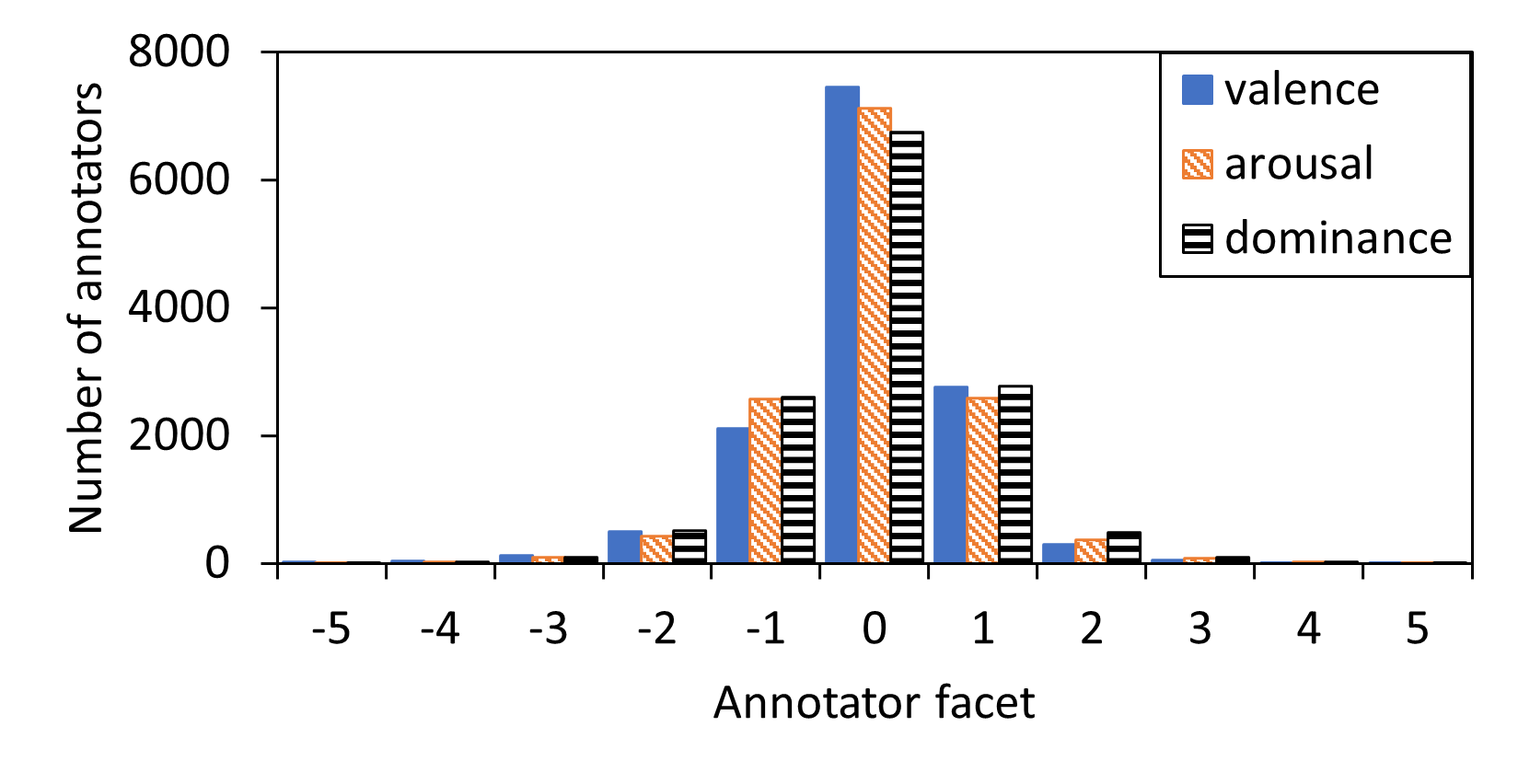}
\caption{Annotator facet in MSP-Podcast ER}
\label{fig:labeller_param_msppodcast}
\end{subfigure}
\begin{subfigure}[b]{0.329\textwidth}
\centering
\includegraphics[width=\textwidth]{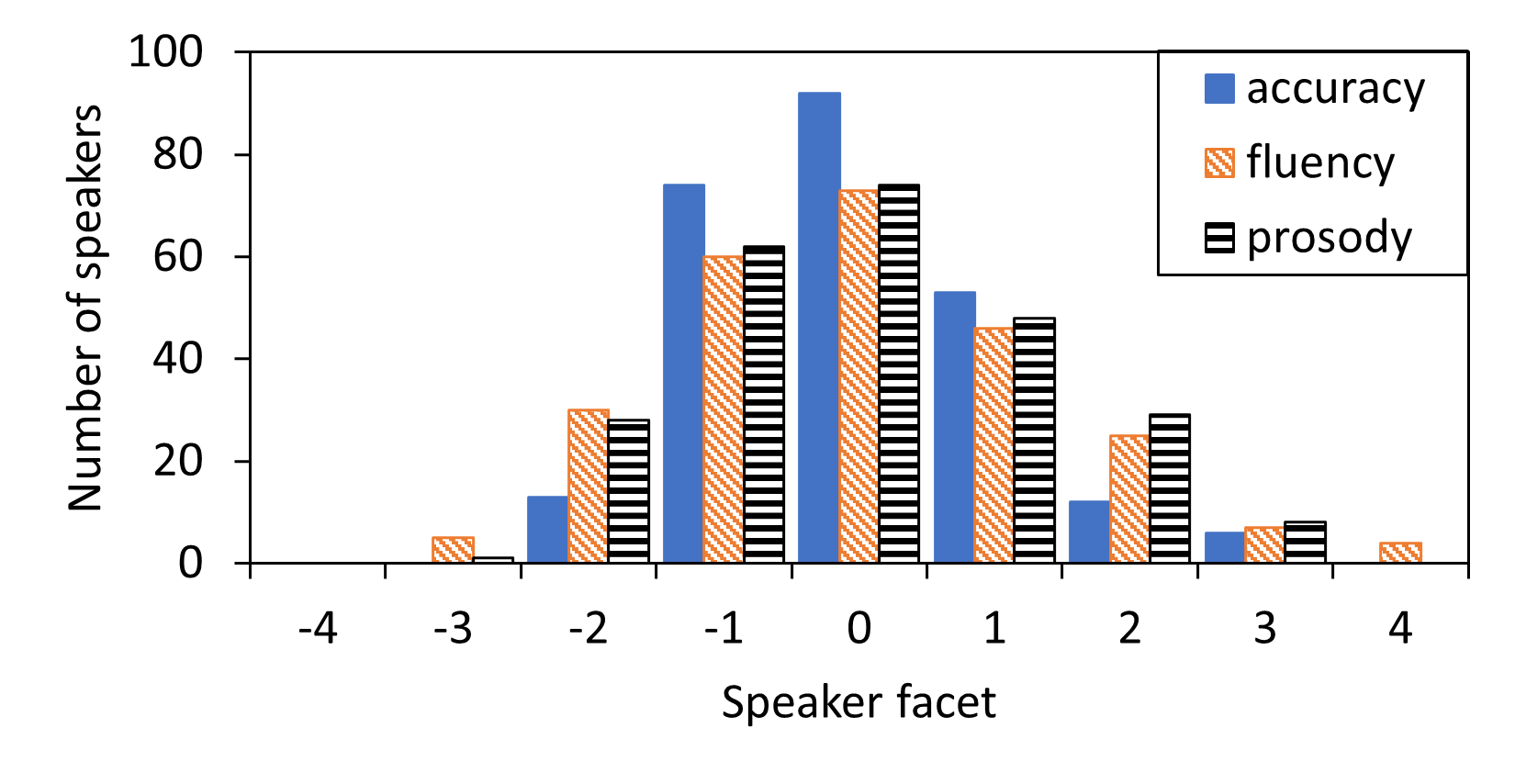}
\caption{Speaker facet in speechocean762 SLA}
\label{fig:speaker_param_speechocean762}
\end{subfigure}
\caption{Distribution of facets from optimised Rasch model for analysis of the datasets}
\label{fig:analysis}
\end{figure*}

In speechocean762, \mbox{Fig.} \ref{fig:correlation_speechocean762_segment_speaker} shows near-perfect correlation between the multi-annotator mean and the reference inferred from a Rasch model dependent on the segment and speaker. This agreement suggests that the Rasch model behaves reasonably, when all datapoints are annotated by the same set of annotators. \mbox{Fig.} \ref{fig:correlation_speechocean762_segment} demonstrates controllability of the Rasch model, by setting it to be independent of the speaker. This reference may be interpreted as the ease of dictating the words in each speech segment fluently, independently of the speaker's ability. This has a lower correlation against the multi-annotator mean, suggesting an expression of independent information. For MSP-Podcast, \mbox{Fig.} \ref{fig:correlation_msppodcast_segment_speaker_emotion} infers the valence from a Rasch model dependent on the segment, speaker, and emotion class. Here, the set of annotators differs between datapoints, yielding a less than perfect correlation against the multi-annotator mean. Unlike the multi-annotator mean, the Rasch model is formulated to accommodate differing bias between sets of annotators, and thus has the theoretical justification to be a better approximation of the ground truth. \mbox{Fig.} \ref{fig:correlation_msppodcast_segment_speaker} again demonstrates controllability by choosing an independence from the emotion class. Although this experiment does not prove that the proposed reference is closer to the unavailable objective ground truth, it at least supports that the Rasch model is computing a reasonable reference and demonstrates the improved flexibility.

\section{Analysis of facets}
\label{sec:analysis}

This paper also proposes to use the Rasch model to analyse the dataset characteristics. This allows insights to be drawn about the dataset, which can guide system design and future improvements. This is done by first choosing the facets, to include confounders that are intended to be analysed. The Rasch model is then optimised on the dataset. The optimised facet values provide insights into the rank ordering of these confounders. For example, $\bm{c}$ ranks the annotators by severity, allowing any outliers, and the most and least severe annotators to be identified, even if the datapoints have different annotators. A facet's dynamic range also indicates its strength of influence.

\mbox{Fig.} \ref{fig:analysis} demonstrates example analyses. \mbox{Fig.} \ref{fig:emotion_param_msppodcast} shows the emotion facet for all ordinal aspects in MSP-Podcast. Examples of insights from the Rasch facets are that datapoints with emotion classes of \emph{happy} and \emph{surprise} tend to have higher valence, arousal, and dominance annotations. This may suggest that for these two emotions, on average the speakers may not experience much resistance against expressing high aspect values. On the other hand, for \emph{fear} and \emph{disgust}, the speakers on average may be more resistant to expressing high aspect values. Most emotions show common trends between all aspects, except \emph{anger} with high resistance for valence, and the lowest resistances for arousal and dominance. \mbox{Fig.} \ref{fig:labeller_param_msppodcast} and \ref{fig:speaker_param_speechocean762} show histograms of the MSP-Podcast annotator and speechocean762 speaker facets respectively. The distributions are bell-shaped around zero. The uni-modality suggests that most annotators and speakers exhibit similar behaviours around the mode. If instead a multi-modal distribution is observed, this would suggest that the population of annotators or speakers may be composed of sub-populations with distinct behaviours. This may then indicate a need to check the annotator or speaker populations, or the annotation process. From the optimised facets in MSP-Podcast, the most and least severe annotators are identified as \emph{11698} and \emph{13440}, \emph{11698} and \emph{13903}, and \emph{12244} and \emph{12361} for valence, arousal, and dominance respectively. The annotators at the ends of the severity spectrum may be identified for more thorough checking. In particular, \emph{11698} is the most severe for both valence and arousal, suggesting a consistent bias. In speechocean762, the weakest and strongest speakers are \emph{9608} and \emph{1099} respectively, for all aspects.

\section{Model selection}
\label{sec:model_selection}

Finally, this paper proposes to use a Rasch model to compare competing task models, and thus aid in model selection. The scenario is that multiple task models have been developed, and the system designer now needs to choose one of them to deploy. Each task model is treated as being an annotator. A Rasch model is then optimised on the annotations from all human annotators together with the predictions from the frozen task models. The optimised annotator facet reveals how the task models rank against the human annotators and each other. This information is complementary to standard performance metrics, and may help to identify issues during system development and to select the task model that is most appropriate for the application. For example, perhaps two models are found to have comparable performances as measured by standard metrics, but one is found to be more severe, while the other is more lenient in its predictions. Then, the system designer may either consider adopting the more severe or lenient model, depending on the requirements of the application. Alternatively, after gaining this insight, the system designer may consider modifying the model development pipeline to avoid such extreme severity or leniency, and to instead yield a more balanced model.

To demonstrate the ability of the Rasch model to provide complementary insights for task model comparison, consider two SLA models, taken from \cite{wong2023gpdatauncertainty}. The two task models have different architectures. Both models used the same input features of Wav2Vec 2.0 XLSR-53 \cite{conneau2021} embeddings, goodness-of-pronunciation \cite{witt2000}, log phoneme posterior \cite{hu2015}, log posterior ratio \cite{hu2015}, tempo \cite{huayunzhang2021}, and pitch \cite{ghahremani2014} extracted from the input speech. Phoneme embedding features were also computed using a continuous skip-gram model \cite{mikolov2013}. These features were concatenated together per phoneme. The feature sequence was then used as input to 3 transformer encoder layers \cite{vaswani2017}, followed by attention pooling to convert from a phoneme sequence to a sentence-level representation. In the first model, the sentence embedding was parsed through a ReLU hidden layer and a sigmoid output, which was then scaled to the SLA output score range. In the second model, the sentence embedding was used as input to a variational Gaussian Process (GP) \cite{titsias2009}, from which the output SLA score was computed. The differences between the output designs yield diverse model behaviours. In this isolated demonstration, the Rasch model is used for the sole purpose of task model comparison, and not for task model training or evaluation. This is because the purpose is to demonstrate the Rasch model being applied solely for model comparison, without confounding influence of the Rasch model if used also for task model training and evaluation. The task models were thus trained and evaluated against a standard reference, computed as a mean between the multiple annotator scores. The sentence-level pronunciation accuracy of the speechocean762 dataset was used as the output score. The entire first SLA model was trained using a mean squared error criterion. From the sentence embeddings computed by this trained first model, the variational GP output of the second model was then trained by maximising the evidence lower bound. This used the \emph{train} partition of the dataset, which comprises 2500 segments with 125 speakers. More details of the task model development can be found in \cite{wong2023gpdatauncertainty}. Inference was performed on the \emph{test} partition, which comprises 2500 segments from a different 125 speakers. During inference, the hypothesised pronunciation accuracies of both models were rounded to the closest integers.

The Rasch model is used to compare the multiple task models as follows. After training the task models, the pronunciation accuracies are inferred over the test set. The task models are then each treated as if they were a human annotator, and their hypotheses are treated as the annotations from a new annotator. The hypothesised accuracies from the two models are thus used together with the annotations from the 5 human annotators, to optimise a Rasch model over the \emph{test} set. This collection of annotations was first verified to be fully connected. Finally, after optimisation, the now 7-dimensional (2 task models and 5 human annotators) annotator facet, $\bm{c}$, provides insights about the annotation bias of the task models and human annotators.

\begin{figure}[t]
\centering
\includegraphics[width=0.475\textwidth]{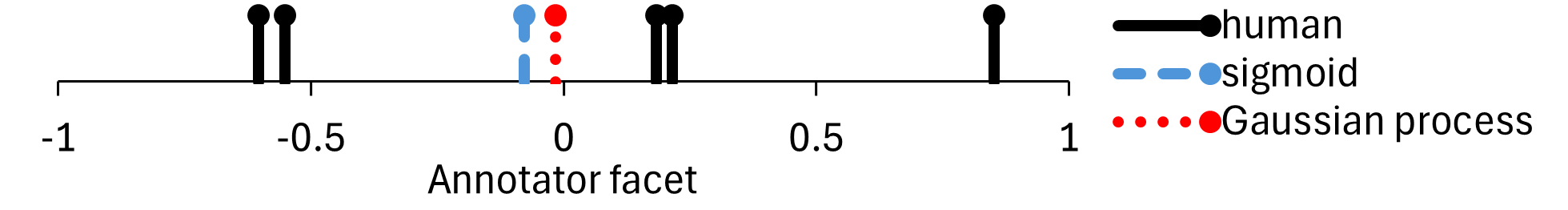}
\caption{Severity of models and annotators in speechocean762}
\label{fig:model_selection}
\end{figure}

\mbox{Fig.} \ref{fig:model_selection} shows the annotator facets from this Rasch model. The facets for the human annotators are shown in black, that of the sigmoid model is shown as a red dotted line, and that of the GP model is shown as a blue dashed line. The performance of the models, as measured using the Pearson correlation coefficient, are 0.770 for the sigmoid model and 0.756, from \cite{wong2023gpdatauncertainty}, for the GP model. Analysis using the Rasch model provides additional insights that are complementary to the performance metrics. From \mbox{Fig.} \ref{fig:model_selection}, it can be seen that both models have severities close to the midpoint, with less bias away from the midpoint than each human annotator. It is also seen that the sigmoid model is slightly more lenient than the GP model. Thus, even though the sigmoid model yields better performance as measured by the Pearson correlation coefficient, this additional insight allows the system designer to consider using the GP model instead, if the application requires a smaller bias.

Consider the following scenario where task model severity may be more crucial than prediction accuracy. A task model is used within a system that a student practices speaking with, and then gives feedback to the student. For example, to train the student to speak a new language. Feedback given to the student from an overly severe task model may discourage the student. Thus, a less severe task model may be desired to yield better learning outcomes.

An alternative approach to compute a task model's bias is to simply average the hypotheses across all datapoints, and then compare this average between task models. However, such an approach again has strong conditional independence assumptions and does not take into account that the different datapoints are spoken by different speakers, who each have differing abilities. Furthermore, if such an average is compared against an analogous average from each of the human annotators, then the approach does not take into account that each datapoint may have been labelled by a different set of annotators. Using the Rasch model for this task model comparison is a more principled way to accommodate for these confounders.

\section{Conclusion}

This paper has proposed to apply a Rasch model in three ways, with demonstrations on ER and SLA, as a blueprint for other tasks. First, to compute a scalar reference from multiple annotations to facilitate simpler training and evaluation, while accommodating annotator subjectivity, not assuming linearity, and allowing controllability. Second, to gain new insights into the dataset characteristics by ranking confounding variables such as speaker ability and annotator bias. Third, to compare the bias between multiple task models for model selection.

\bibliographystyle{IEEEbib}
\bibliography{refs}

\end{document}